%% file: main.tex
\documentclass[11pt]{article}

\usepackage[preprint]{acl}
\usepackage{times}
\usepackage{latexsym}
\usepackage[T1]{fontenc}
\usepackage[utf8]{inputenc}
\usepackage{microtype}
\usepackage{inconsolata}
\usepackage{amsmath}
\usepackage{amssymb}
\usepackage{amsthm}
\usepackage{booktabs}
\usepackage{graphicx}
\usepackage{xcolor}
\usepackage{enumitem}
\usepackage{xspace}
\usepackage{tikz}
\usetikzlibrary{arrows.meta,calc,positioning}
\usepackage{algorithm}
\usepackage{algpseudocode}

\newtheorem{proposition}{Proposition}
\newcommand{\method}{\textup{\textsc{Convoy}}\xspace}
\newcommand{\topk}{\operatorname{top}_k}

\title{Neighbors Share Challengers: Group Screening and Rent-or-Buy Anchors for
Relayed Sparse Attention Routing}

\author{
Yuxuan Luo$^{*1}$,
Hao Liao$^{*1}$,
Jie Wu$^{2}$,
Wei Song$^{3}$,
Meng Zhan$^{2}$,
Hui Wang$^{1}$\\
$^{1}$School of Computer Science, Chongqing University\\
$^{2}$School of Computer and Information Science, Southwest University\\
$^{3}$School of Information Science and Engineering, Chongqing Jiaotong University
}

\begin{document}
\maketitle

\begin{abstract}
Chunk-level sparse attention can relay each query block's route from the
previous layer and block, score a few candidates exactly, and screen the other
chunks with sign sketches for challengers that could still enter the route.
Two costs remain: every block compares its sketch with every chunk, and full
routes are recomputed at fixed anchors.  We present \method, which screens a
convoy of neighboring blocks, and the query heads that share their key--value
head, once against a center sketch.  By the triangle inequality of the Hamming
distance, a chunk that fails the convoy's enlarged threshold fails every
member's, so the admitted challengers, and hence the routes, are exactly those
of per-block screening.  Anchors become an online rent-or-buy decision within a
factor two of the best schedule in hindsight, and in decoding the positions of
one speculative verification step form a convoy.  On Llama-3.1-8B-Instruct with
DHSA routing at 128K tokens, \method needs 5.6$\times$ fewer sketch comparisons
than per-block screening, cuts router time per layer from 22.6 to 8.2\,ms, raises the
prefill speedup over dense attention from 2.29$\times$ to 2.49$\times$ with
unchanged task scores, and lowers the router's cost in speculative decoding
from 62 to 21\,$\mu$s per token.
\end{abstract}

\section{Introduction}
\label{sec:intro}

\begin{figure*}[t]
\centering
\resizebox{\textwidth}{!}{\input{figures/overview.tex}}
\caption{\method on the toy examples of Appendix~\ref{app:example}.
\textbf{(a)}~Four neighboring query blocks lie within Hamming distance $\rho=57$
of their convoy's center sketch, and their screening thresholds are at most 431, so
no chunk farther than $431+57=488$ from the center can pass any of them: 34 of 40
chunks are pruned by one comparison each.  \textbf{(b)}~Screening each block alone
compares 160 sketch pairs; the convoy compares 4 rows and 40 chunks with the center
and checks the 6 survivors per row, 68 comparisons, and admits exactly the same
challengers.  \textbf{(c)}~The extra cost of relaying grows with the layers since the
last anchor; anchoring once it reaches the cost of a full route, $A=40$, places 4
anchors in 24 layers at a total of 280, the best periodic schedule, against 312 for
anchoring every four layers.}
\label{fig:overview}
\end{figure*}
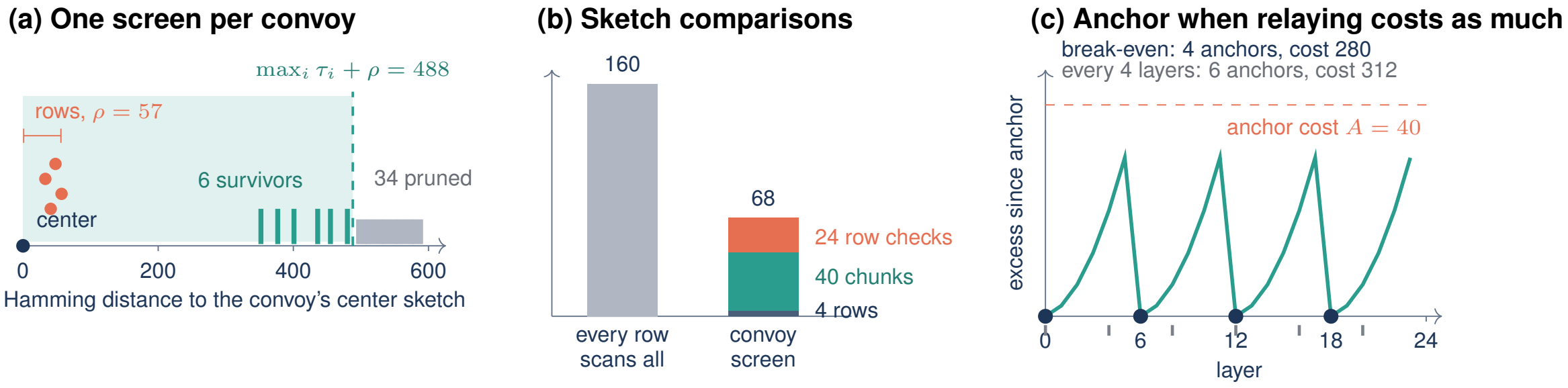

Long-context prefill is dominated by attention, and dynamic sparse attention reduces it
by letting each query block attend to a few key chunks chosen at run time
\citep{jiang2024minference,hanlab2024blocksparse,lai2025flexprefill,xu2025xattention}.
The chunk router itself scores every query block against every key chunk at every
layer and head; DHSA, for example, scores content-aware chunks with pooled queries and
keys \citep{xionglong}.  At 128K tokens this score matrix has millions of entries per
layer, and the sparse kernel does not remove it.

Routes are persistent: a query block tends to select the same chunks as the block
before it and as itself one layer down.  A relayed router exploits this.  It inherits
candidates from these two parents, scores them exactly, and screens the remaining
chunks with sign-random-projection sketches \citep{charikar2002similarity}, admitting as
challengers those whose sketch agrees with the query's often enough that they could
still enter the route; the route is the exact top-$k$ over the candidates and
challengers, and it equals the full route with high probability.  Full routes are
recomputed only at anchors, every few layers.

Two costs dominate such a router.  The first is screening: every query block compares
its sketch with the sketch of every chunk, $n_qn_k$ comparisons per layer and head,
which is why sketch screening pays off only at long contexts.  The second is anchoring:
anchors at a fixed interval compute full rows whether or not the relayed routes have
gone stale, and at an interval of four layers they account for most of the exactly
scored pairs.  Both costs ignore structure that the relay already relies on.
Neighboring query blocks are similar, so their screens largely repeat one another, and
relayed routes go stale at different rates in different parts of the network, so a
fixed anchor interval is too frequent in some places and too rare in others.

We present \method, which addresses both (Figure~\ref{fig:overview}).  A \emph{convoy}
is a group of neighboring query blocks, together with the query heads that share their
key--value head.  \method compares each chunk once with a center sketch for the convoy
and keeps a chunk only if its distance to the center is within the largest member
threshold plus the convoy's radius.  The Hamming distance is a metric, so this test
never discards a chunk that some member admits, and checking the survivors per
member reproduces the per-block screen exactly, with no new approximation.  For
anchors, \method keeps, per convoy, the extra cost that relaying has incurred since the
last anchor and re-anchors when it reaches the cost of a full route.  This is the
break-even rule of the rent-or-buy problem \citep{karlin1988competitive}, and it is
2-competitive with the best anchor schedule in hindsight when staleness raises the cost
of relaying monotonically.

On Llama-3.1-8B-Instruct with DHSA routing at 128K tokens, convoys of about eleven rows leave 8.4\%
of the chunks as survivors, which cuts sketch comparisons by 5.6$\times$; with rent-or-buy anchors, router
time per layer falls from 22.6\,ms with per-block screening to 8.2\,ms, within 11\% of a hindsight-optimal anchor
schedule, and task scores do not change.

Our contributions are:
\begin{itemize}[leftmargin=*,nosep]
  \item \textbf{Convoy screening.}  A group screen based on the triangle inequality of
  the Hamming distance that prunes chunks for a whole convoy at once and admits exactly
  the challengers of per-block screening, so routes keep the guarantee of the relayed
  router.
  \item \textbf{Adaptive convoys.}  Convoys grow along positions and across the query
  heads of a key--value group and split when their radius grows, with a cost model that
  sets the convoy size.
  \item \textbf{Rent-or-buy anchors.}  An online anchor rule that is within a factor two
  of the best schedule in hindsight, in place of a fixed anchor interval.
  \item \textbf{Speculative decoding.}  In decoding, the draft positions verified in one
  step form a convoy, and anchors follow the same rule across steps.
\end{itemize}

\section{Preliminaries}
\label{sec:prelim}

\paragraph{Relayed routing.}
At layer $\ell$ and key--value head $h$, a chunk router forms query-block representations
$q_i$, $i\le n_q$, and key-chunk representations $k_j$, $j\le n_k$, and routes block $i$ to
$R_i=\topk\{s_{ij}\}_j$ with $s_{ij}=q_i^\top k_j$, over the causally visible chunks.  A
relayed cell $(i,\ell)$ scores exactly a deterministic candidate set $D_i^\ell$: the routes
of its depth parent $(i,\ell-1)$ and position parent $(i-1,\ell)$, the near misses of the
depth parent, and the sink and recent chunks.  Let $\alpha_i$ be the $k$-th largest score in
$D_i^\ell$; every member of the true route outside $D_i^\ell$ scores at least $\alpha_i$.

\paragraph{Sketch screening.}
Keys and queries are mapped to the unit sphere by a norm augmentation,
$\tilde k_j=[k_j/U;\sqrt{1-\lVert k_j\rVert^2/U^2}]$ and $\tilde q_i=[q_i/\lVert q_i\rVert;0]$
with $U\ge\max_j\lVert k_j\rVert$, so that $\tilde q_i^\top\tilde k_j=s_{ij}/(\lVert q_i\rVert U)$
\citep{shrivastava2014alsh,neyshabur2015symmetric}.  $B$ shared Gaussian projections give
each vector a sketch of $B$ sign bits, and for vectors at angle $\phi$ the Hamming distance
$d$ of their sketches is a sum of $B$ independent Bernoulli variables with mean $\phi/\pi$
\citep{charikar2002similarity}.  With $p(s)=1-\arccos(s/(\lVert q_i\rVert U))/\pi$ and a
margin $t$, row $i$ admits the challengers
\begin{equation}
\begin{aligned}
  C_i&=\{j\notin D_i^\ell:\ d(\sigma_i,\kappa_j)\le\tau_i\},\\
  \tau_i&=B\bigl(1-p(\alpha_i)+t\bigr),
\end{aligned}
  \label{eq:screen}
\end{equation}
where $\sigma_i$ and $\kappa_j$ are the sketches of $\tilde q_i$ and $\tilde k_j$.  The route
$\topk$ over $D_i^\ell\cup C_i$ equals the true route with probability at least $1-ke^{-2Bt^2}$,
because each true route member outside $D_i^\ell$ fails the screen with probability at most
$e^{-2Bt^2}$ by Hoeffding's inequality.  Computing every $d(\sigma_i,\kappa_j)$ takes $n_qn_kB/w$
word operations per layer and head for machine words of $w$ bits.

\section{\method}
\label{sec:method}

\subsection{Convoy Screening}
\label{sec:convoy}

A convoy $G$ is a set of rows: query blocks, possibly from several query heads of one
key--value group, whose thresholds $\tau_i$ have been computed from their deterministic
candidates.  Let $\bar q_G$ be the mean of the rows' unit queries $\tilde q_i$, $c_G$ the sketch
of $\bar q_G/\lVert\bar q_G\rVert$, and
\[
  r_i=d(\sigma_i,c_G),\qquad \rho_G=\max_{i\in G}r_i .
\]
\method computes $d(c_G,\kappa_j)$ once per chunk and keeps the survivors
\begin{equation}
  S_G=\bigl\{j:\ d(c_G,\kappa_j)\le\max_{i\in G}(\tau_i+r_i)\bigr\}.
  \label{eq:group}
\end{equation}
Each row then checks only its survivors that pass its own prefilter,
$d(c_G,\kappa_j)\le\tau_i+r_i$, against its own sketch, $d(\sigma_i,\kappa_j)\le\tau_i$.  By the
triangle inequality, $d(\sigma_i,\kappa_j)\ge d(c_G,\kappa_j)-r_i$, so a chunk outside the
prefilter of row $i$ cannot pass the screen of row $i$, and the challengers that each row
admits are exactly those of Equation~\ref{eq:screen} (Proposition~\ref{prop:exact}).  This
is the pivot-based elimination of metric search \citep{mico1994laesa}, with the convoy's
center as the pivot.

\subsection{Forming Convoys}
\label{sec:form}

Neighboring query blocks have similar queries, so \method forms convoys from runs of
consecutive blocks and adds the query heads of the same key--value group, which share the
chunk sketches under grouped-query attention \citep{ainslie2023gqa}.  The cost of a convoy
of $|G|$ rows is
\begin{equation}
  \mathrm{cost}(G)=\frac Bw\Bigl(n_k+|G|+\sum_{i\in G}|S_{G,i}|\Bigr),
  \label{eq:cost}
\end{equation}
where $S_{G,i}\subseteq S_G$ is the prefilter of row $i$, against $|G|\,n_kB/w$ for screening
each row alone.  A larger convoy amortizes the $n_k$ term over more rows but has a larger
radius, which lets more chunks through.  \method therefore grows a convoy along positions
while its radius stays below a bound $\rho_{\max}$, and splits a convoy whose survivors
exceed a fraction $\phi$ of the chunks, in which case the two halves are screened as convoys of
their own.  The radius bound and the survivor fraction are read off
Equation~\ref{eq:cost} so that a convoy never costs more than screening its rows alone.

\begin{table*}[t]
\centering
\small
\setlength{\tabcolsep}{5pt}
\begin{tabular}{lrrrrrr}
\toprule
Method & RULER-128K & NIAH-128K & LongBench & Recall & Router & TTFT speedup \\
\midrule
Dense attention & 84.8 & 98.1 & 44.8 & 100\% & -- & 1.00$\times$ \\
DHSA, full routing & 77.4 & 96.2 & 43.9 & 100\% & 43.8\,ms & 2.05$\times$ \\
Per-row relay, anchors/4 & 77.4 & 96.2 & 43.9 & 99.9998\% & 22.6\,ms & 2.29$\times$ \\
\method, anchors/4 & 77.4 & 96.2 & 43.9 & 99.9998\% & 10.9\,ms & 2.43$\times$ \\
\method, rent-or-buy & 77.4 & 96.2 & 43.9 & 99.9998\% & 8.2\,ms & 2.49$\times$ \\
\bottomrule
\end{tabular}
\caption{End-to-end prefill on Llama-3.1-8B-Instruct at 128K tokens.  All sparse rows use the same
DHSA routes up to the route misses of relayed screening, which \method does not change; recall is the
share of the full router's route members found, router is the routing time per layer, aggregated over
query blocks and key--value heads, anchors/4 anchors every four layers, and TTFT speedup is relative to
dense attention.}
\label{tab:main}
\end{table*}

\subsection{Rent-or-Buy Anchors}
\label{sec:anchor}

An anchor computes a full route for a row, which costs $A$ and resets its relay: the
near misses that the next layer inherits come from a full row again.  A relayed row costs a
baseline $b$ plus an excess that grows as the relay goes stale, because near misses taken
from candidate sets rather than full rows are weaker candidates, $\alpha_i$ falls, the
threshold $\tau_i$ widens, and more challengers pass.  \method measures this excess online, as
the number of exact scores and survivor checks beyond those of the first relayed layer after
an anchor, and keeps its running sum $E$ per convoy since the last anchor.  Before a layer, a
convoy is anchored if relaying it brings $E$ to the excess cost $a=A-b$ of an anchor or
above; otherwise it is relayed and $E$ grows.  The rule needs no anchor interval, and convoys in
stable parts of the network are anchored rarely, while convoys whose routes churn are
anchored often.  The first layer and the first query block are always anchors.

\begin{algorithm}[t]
\caption{\method for one layer and key--value head.}
\label{alg:convoy}
\small
\begin{algorithmic}[1]
\State sketch all key chunks once per layer: $\kappa_j$
\For{each convoy $G$}
  \If{$E_G+\hat f_G\ge a$} full routes for $G$; $E_G\gets0$; \textbf{continue} \EndIf
  \For{$i\in G$} score $D_i^\ell$ exactly; $\tau_i\gets B(1-p(\alpha_i)+t)$ \EndFor
  \State $c_G\gets$ sketch of the mean query;\ $r_i\gets d(\sigma_i,c_G)$
  \State $S_G\gets\{j:d(c_G,\kappa_j)\le\max_i(\tau_i+r_i)\}$
  \For{$i\in G$}
    \State $C_i\gets\{j\in S_G:d(c_G,\kappa_j)\le\tau_i+r_i,\ d(\sigma_i,\kappa_j)\le\tau_i\}$
    \State $R_i\gets\topk$ over $D_i^\ell\cup C_i$ by exact scores
  \EndFor
  \State $E_G\gets E_G+{}$measured excess of this layer
\EndFor
\end{algorithmic}
\end{algorithm}

\noindent
In Algorithm~\ref{alg:convoy}, $\hat f_G$ is the excess the convoy incurred at its previous
layer, which serves as the forecast of the next layer's excess.  Under the monotonicity assumed in
Proposition~\ref{prop:anchor} it can only understate the next excess, so the rule relays at most one
layer more per phase than with an exact forecast.

\subsection{Decoding and Speculative Verification}
\label{sec:decode}

During decoding, each step has a single query per head, and the previous step is the position
parent.  With speculative decoding \citep{leviathan2023fast}, a verification step scores
$\gamma+1$ positions at once; their queries are consecutive and similar, so \method screens them
as one convoy, together with the query heads of the key--value group.  Chunk sketches are
computed once, when a chunk is completed, and the rent-or-buy rule runs across steps instead of
layers, so a head whose routes stay stable for many steps is re-anchored rarely.

\section{Analysis}
\label{sec:analysis}

Proofs are in Appendix~\ref{app:proofs}.

\begin{proposition}[Exact pruning]
\label{prop:exact}
For every convoy and row $i\in G$, the challengers admitted by \method equal $C_i$ of
Equation~\ref{eq:screen}.  Hence the routes of \method are identical to those of per-row
screening with the same sketches, and each equals the true route with probability at least
$1-ke^{-2Bt^2}$.
\end{proposition}

\noindent
The pruning uses only the metric property of the Hamming distance and the sketches already
computed, so it adds no failure probability and holds for any choice of center.

\begin{proposition}[Survivors]
\label{prop:survive}
Let $\phi_{Gj}$ be the angle between $\bar q_G$ and $\tilde k_j$, and treat the thresholds
$T_G=\max_i(\tau_i+r_i)$ as fixed.  A chunk with $B\phi_{Gj}/\pi\ge T_G+tB$ survives with probability
at most $e^{-2Bt^2}$, so
\[
  \mathbb E|S_G|\le\bigl|\{j:\ B\phi_{Gj}/\pi<T_G+tB\}\bigr|+n_ke^{-2Bt^2}.
\]
\end{proposition}

\noindent
Survivors are thus the chunks whose angle to the convoy's mean query is within the widest
member threshold, widened by the radius; unrelated chunks, whose angles are near $\pi/2$ and
whose distances concentrate near $B/2$, are pruned when the widest threshold plus the radius
stays below $B/2-tB$.  With Equation~\ref{eq:cost}, screening a convoy costs a fraction
$1/|G|+\mathbb E|S_{G,i}|/n_k$ of screening its rows alone.

\begin{proposition}[Rent-or-buy anchors]
\label{prop:anchor}
Fix a convoy, and suppose that relaying it at staleness $s\ge1$, the number of layers since its
last anchor, costs $b+f(s)$ with $f$ nondecreasing and $0\le f(s)\le a$, and that an anchor costs
$b+a$.  Over any number of layers, the break-even rule of Section~\ref{sec:anchor} with an exact forecast
of the next excess pays an excess over the baseline of at most $2\,\mathrm{OPT}+2a$, where
$\mathrm{OPT}$ is the smallest excess of any anchor schedule chosen with knowledge of $f$ and the
number of layers.  With the forecast $\hat f=f(s)$ of the last layer, the bound becomes
$(2+\Delta/a)\,\mathrm{OPT}+3a$, where $\Delta=\max_s\bigl(f(s+1)-f(s)\bigr)$.
\end{proposition}

\noindent
The factor two is the best possible for a deterministic online rule in this setting, as in the
classical rent-or-buy problem \citep{karlin1988competitive,borodin1998online}.  A fixed interval
$H$ has no such guarantee: if $f$ stays zero, it pays an anchor every $H$ layers that the
break-even rule never pays, and if $f$ grows fast, it relays through layers that the rule
anchors.

\paragraph{Cost.}
Per layer and head, \method costs $O\bigl((n_q+n_k)Bd\bigr)$ for sketches, as per-row screening
does, $\frac Bw\sum_G(n_k+|G|+\sum_i|S_{G,i}|)$ for screening, and $O(d)$ per exactly scored
candidate and per anchored row.  For convoys of $|G|$ rows with survivor fraction $\phi$, screening
falls by a factor of about $1/(1/|G|+\phi)$.

\section{Experiments}
\label{sec:experiments}

\subsection{Setup}
\label{sec:setup}

\paragraph{Model and configuration.}
We use Llama-3.1-8B-Instruct on one A100-80GB GPU at batch size 1, with DHSA routing
\citep{xionglong} over 128-token query blocks.  Key chunks are DHSA's semantic chunks, aligned to 256-token
tiles, with an average of about 1,024 tokens and a range of 256 to 2,048; each block routes to $k=16$
chunks.  At the end of a 128K-token sequence, a route covers about 16K tokens, or 12.5\% of the context,
and with the sink and local regions the average exact density over the causal triangle is about
25\%.  Sketches have $B=1{,}024$ bits and the margin is $t=0.08$.  Convoys grow while their
radius stays below $\rho_{\max}=64$ bits and split when survivors exceed a fraction
$\phi=0.25$ of the chunks.  The fixed-anchor baseline anchors every four layers.  Contexts have
128K tokens unless stated otherwise, and results are averaged over three seeds.

\paragraph{Benchmarks and metrics.}
We report RULER \citep{hsieh2024ruler} and needle retrieval at 128K tokens, and LongBench
\citep{bai2024longbench}.  \emph{Route-member recall} is the share of the full router's route members that
a method's routes contain, and the \emph{exact-route rate} the share of rows whose route equals the full
router's.  \emph{Router time} is the time spent finding routes per layer, aggregated over all query blocks
and key--value heads, and TTFT speedup is measured against dense attention computed by FlashAttention-2
\citep{dao2024flashattention2}, which takes about 13.2\,s at 128K tokens.  We
compare full DHSA routing, relayed routing with per-row screening and anchors every four layers,
\method screening with the same anchors, and \method with rent-or-buy anchors.

\subsection{Screening Cost and Route Exactness}
\label{sec:screening}

\begin{figure}[t]
\centering
\includegraphics[width=\columnwidth]{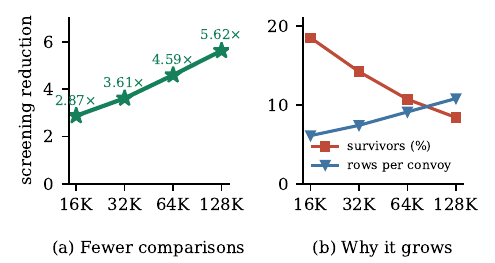}
\caption{Convoy screening from 16K to 128K tokens: \textbf{(a)}~reduction in sketch comparisons
relative to per-row screening; \textbf{(b)}~mean rows per convoy and survivor fraction.  Values are
in Table~\ref{tab:screening}.}
\label{fig:screening}
\end{figure}

Figure~\ref{fig:screening} shows that convoy screening needs 2.87$\times$ fewer sketch comparisons than
per-row screening at 16K tokens and 5.62$\times$ fewer at 128K (Table~\ref{tab:screening}).  The gain
grows with length for two reasons that Equation~\ref{eq:cost} separates: convoys grow from 6.1 to 10.8
rows, because longer contexts have more neighboring blocks within the radius bound, and survivors fall
from 18.5\% to 8.4\% of the chunks, because a larger share of chunks is unrelated to any given convoy.
The measured comparison shares, from 34.9\% to 17.8\%, match $1/|G|$ plus the survivor fraction for these values.  As
Proposition~\ref{prop:exact} requires, every row admits exactly the challengers of per-row screening, and
the two agree on 100\% of admitted challengers.  Both reach a route-member recall of 99.9998\% and an
exact-route rate of 99.9968\%, within the bounds for $B=1{,}024$ and $t=0.08$: $e^{-2Bt^2}=2.03\cdot10^{-6}$
per route member and $ke^{-2Bt^2}=3.25\cdot10^{-5}$ per route for $k=16$.

\subsection{End-to-End Prefill}
\label{sec:e2e}

Table~\ref{tab:main} gives the end-to-end results at 128K tokens.  Task quality is identical for all
routers, 77.4 on RULER-128K, 96.2 on needle retrieval, and 43.9 on LongBench, because \method changes
how routes are found, not which routes DHSA prefers; the gap to dense attention is DHSA's own.  Router
time per layer falls from 43.8\,ms with full routing and 22.6\,ms with per-row relaying to 10.9\,ms with
convoy screening and 8.2\,ms with rent-or-buy anchors, 2.8$\times$ faster than per-row relaying; over 32
layers, routing takes 0.26\,s instead of 1.40\,s.  TTFT falls from 6.44\,s with full routing to 5.30\,s,
and the speedup over dense attention rises from 2.29$\times$ with per-row relaying to 2.49$\times$; the sparse
attention kernel remains the largest cost of prefill.

\subsection{Anchors}
\label{sec:anchors}

\begin{table}[t]
\centering
\small
\setlength{\tabcolsep}{3pt}
\begin{tabular}{lrrrr}
\toprule
Policy & Anchors & Anchor & Relay & Router \\
\midrule
Every 2 layers & 16.0 & 9.8 & 3.1 & 12.9 \\
Every 4 layers & 8.0 & 5.4 & 5.5 & 10.9 \\
Every 8 layers & 4.0 & 3.1 & 7.5 & 10.6 \\
Rent-or-buy & 5.7 & 3.9 & 4.3 & 8.2 \\
Hindsight oracle & 4.9 & 3.5 & 3.9 & 7.4 \\
\bottomrule
\end{tabular}
\caption{Anchor schedules with convoy screening.  The anchor count is per convoy per 32-layer pass; anchor
work, relay and screening work, and router time are averages per layer in ms.}
\label{tab:anchors}
\end{table}

Table~\ref{tab:anchors} compares anchor schedules.  Fixed intervals trade anchor work against relay
work: anchoring every two layers spends 9.8\,ms on anchors and 3.1\,ms on relaying, every eight layers
3.1\,ms and 7.5\,ms, and no fixed interval gets below 10.6\,ms.  The rent-or-buy rule places 5.7 anchors
per pass where relaying has become expensive and reaches 8.2\,ms, within 11\% of the hindsight oracle,
7.4\,ms with 4.9 anchors, and well inside the factor of two of Proposition~\ref{prop:anchor}.

\subsection{Decoding and Speculative Verification}
\label{sec:decode-results}

\begin{table}[t]
\centering
\small
\setlength{\tabcolsep}{2.5pt}
\begin{tabular}{lrrr}
\toprule
Router & $\mu$s/token & tok/s & Accept. \\
\midrule
Per-position screening & 62 & 61.2 & 73.4\% \\
Position convoy & 31 & 65.8 & 73.4\% \\
\quad + query heads of the group & 25 & 67.1 & 73.4\% \\
\quad + rent-or-buy anchors & 21 & 68.3 & 73.4\% \\
\bottomrule
\end{tabular}
\caption{Speculative decoding with drafts of four tokens at 128K tokens: router time per token, tokens
per second in verification, and acceptance rate.}
\label{tab:spec}
\end{table}

Table~\ref{tab:spec} decodes with drafts of four tokens at 128K tokens.  Screening the verified positions
as one convoy halves router time per token, from 62 to 31\,$\mu$s; adding the query heads of each
key--value group lowers it to 25\,$\mu$s, and rent-or-buy anchors across steps to 21\,$\mu$s, a third of
per-position screening.  Verification throughput rises from 61.2 to 68.3 tokens per second, 12\% more.  The
acceptance rate stays at 73.4\%, because every position admits the same challengers as alone and its route,
and hence its output, is unchanged.

\subsection{Ablations}
\label{sec:ablation}

\begin{table}[t]
\centering
\small
\setlength{\tabcolsep}{2.5pt}
\begin{tabular}{lrrrr}
\toprule
Variant & Comp. & Surv. & Router & TTFT \\
\midrule
\method, mean center & 17.8\% & 8.4\% & 8.2 & 2.49$\times$ \\
No head grouping & 29.6\% & 8.1\% & 11.3 & 2.44$\times$ \\
No splitting & 27.4\% & 20.8\% & 11.9 & 2.43$\times$ \\
Medoid center & 19.2\% & 9.0\% & 8.7 & 2.47$\times$ \\
First-row center & 28.7\% & 17.5\% & 10.8 & 2.44$\times$ \\
Majority center & 18.6\% & 9.2\% & 8.4 & 2.48$\times$ \\
Fixed 4-block convoys & 17.4\% & 10.9\% & 8.4 & 2.48$\times$ \\
Anchors every 4 layers & 17.8\% & 8.4\% & 10.9 & 2.43$\times$ \\
\bottomrule
\end{tabular}
\caption{Ablations at 128K tokens: sketch comparisons as a share of per-row screening, survivor fraction,
router time per layer in ms, and TTFT speedup over dense attention.  Every variant admits the same
challengers as per-row screening.}
\label{tab:ablation}
\end{table}

Table~\ref{tab:ablation} varies one component at a time.  Every variant admits the same challengers as
per-row screening, by Proposition~\ref{prop:exact}, so route recall does not change; only the cost does.
Without the query heads of the key--value group, convoys have fewer rows, so the per-chunk comparison
with the center is shared less, and comparisons rise from 17.8\% to 29.6\% at an unchanged survivor
fraction.  Without adaptive splitting, convoys are larger but looser: their survivor fraction more than
doubles, to 20.8\%, and comparisons rise to 27.4\%.  The two mechanisms thus address different terms of
Equation~\ref{eq:cost}.  Among centers, the mean query is best, the bitwise majority and the medoid row are
close, at 18.6\% and 19.2\%, and the first row of the convoy is a poor pivot, with 17.5\% survivors.  Fixed convoys of four
query blocks, 16 rows with the four query heads of each key--value group, need about as many comparisons,
17.4\%, close to $1/16+10.9\%$, but leave more survivors than adaptive convoys, 10.9\% against 8.4\%, and
route slightly slower, 8.4 against 8.2\,ms per layer; anchoring every four layers keeps the screening cost but raises
router time from 8.2 to 10.9\,ms.

\section{Related Work}
\label{sec:related}

\paragraph{Dynamic sparse routing.}
MInference selects structured patterns per head \citep{jiang2024minference}, block-sparse
attention selects fixed blocks \citep{hanlab2024blocksparse}, FlexPrefill adapts patterns and
budgets to the input \citep{lai2025flexprefill}, XAttention scores blocks by antidiagonal sums
\citep{xu2025xattention}, and DHSA routes query blocks to content-aware chunks \citep{xionglong}.
Native Sparse Attention trains block selection and shares it across the query heads of a group
\citep{yuan2025nsa}.  \method changes none of these routes; it lowers the cost of finding them.

\paragraph{Reuse across layers and steps.}
Cross-Layer Attention shares key--value states between layers \citep{brandon2024crosslayer}, and
TidalDecode reuses token selections between a few full-attention layers during decoding
\citep{yang2024tidaldecode}.  Relayed routing reuses route indices across layers and blocks and
rescores them; \method shares the screen among neighbors and decides online when reuse should
stop.

\paragraph{Hashing for attention.}
Reformer buckets queries and keys with locality-sensitive hashing \citep{kitaev2020reformer},
MagicPIG samples keys with LSH \citep{chen2025magicpig}, HashAttention learns bit signatures
\citep{desai2024hashattention}, and Quest bounds page scores with channel extrema
\citep{tang2024quest}.  Sign sketches estimate angles \citep{charikar2002similarity}, and asymmetric
transforms reduce inner-product search to angular search
\citep{shrivastava2014alsh,neyshabur2015symmetric}.

\paragraph{Metric pruning and online decisions.}
Pivot-based search prunes candidates with the triangle inequality \citep{mico1994laesa}; \method uses
the center of a convoy of queries as a pivot in Hamming space.  The break-even rule for anchors is
the deterministic rent-or-buy strategy of competitive analysis
\citep{karlin1988competitive,borodin1998online}.

\section{Conclusion}
\label{sec:conclusion}

Relayed sparse attention routing already reuses routes between neighbors; \method makes neighbors
share the remaining work as well.  A convoy of similar query blocks and heads is screened once
against a center sketch, the triangle inequality of the Hamming distance makes this exact, and only
survivors are checked per block.  Anchors stop following a fixed interval and become a rent-or-buy
decision with a factor-two guarantee, and in decoding the positions of a speculative verification
step travel as one convoy.  At 128K tokens, this makes routing 2.8$\times$ faster than per-block relaying
without changing a single admitted challenger.

\section*{Limitations}

Convoy screening helps only when neighboring rows are similar; across topic boundaries the radius
grows, convoys split, and the cost approaches that of per-row screening.  The exactness of
Proposition~\ref{prop:exact} is relative to per-row screening, so routes inherit its probabilistic
guarantee and its sensitivity to arithmetic precision.  The competitive bound for anchors assumes that
staleness raises the cost of relaying monotonically; when costs fluctuate, the rule still runs but
the bound does not apply.  Sketches are still computed for every chunk and query, so their
construction cost remains.

\bibliography{refs}

\newpage
\appendix

\section{Worked Example}
\label{app:example}

\paragraph{Panels (a) and (b).}
Sketches have $B=1{,}024$ bits.  Four neighboring rows have distances $r_i=41,57,33,48$ to the center
sketch, so $\rho=57$, and thresholds $\tau_i=420,405,431,412$, so the convoy threshold of
Equation~\ref{eq:group} is at most $\max_i\tau_i+\rho=431+57=488$; per row, the prefilters
$\tau_i+r_i$ are $461$, $462$, $464$, and $460$.  Of 40 chunks, six lie within 488 of the center, at
distances 352, 377, 401, 436, 455, and 480, and 34 lie between 495 and 590 and are pruned.  Screening
each row alone takes $4\cdot40=160$ sketch comparisons; the convoy takes $4$ for the rows' distances to
the center, $40$ for the chunks, and at most $4\cdot6=24$ for the survivors, 68 in total, and the rows
admit the same challengers as alone.

\paragraph{Panel (c).}
The excess of relaying at staleness $s$ is $f(s)=2s$, and an anchor's excess is $a=40$.  After an
anchor, relaying for five layers accumulates $2+4+6+8+10=30$; a sixth brings the sum to 42, so the
rule anchors, and so does the forecast rule, since $30+10\ge40$.  Over 24 layers, it anchors at layers 0, 6, 12, and 18 and pays $4\cdot(40+30)=280$.
Among periodic schedules with period $P$, the cost per period is $40+P(P-1)$, which per layer is
smallest at $P=6$, so 280 is also the best periodic cost.  Anchoring every four layers pays
$6\cdot(40+2+4+6)=312$, and every eight layers $3\cdot(40+56)=288$.

\section{Proofs}
\label{app:proofs}

\paragraph{Proposition~\ref{prop:exact}.}
The Hamming distance is a metric on sketches, so
$d(\sigma_i,\kappa_j)\ge d(c_G,\kappa_j)-d(c_G,\sigma_i)=d(c_G,\kappa_j)-r_i$.  If
$d(c_G,\kappa_j)>\tau_i+r_i$, then $d(\sigma_i,\kappa_j)>\tau_i$, and $j\notin C_i$.  Every chunk of $C_i$
therefore lies in the prefilter of row $i$, which is contained in $S_G$, and \method applies the test
$d(\sigma_i,\kappa_j)\le\tau_i$ of Equation~\ref{eq:screen} to every chunk of the prefilter, so it admits
exactly $C_i$.  The candidate sets and exact scores are those of per-row screening, so the routes are
identical, and the probability bound is that of per-row screening.

\paragraph{Proposition~\ref{prop:survive}.}
For a fixed chunk, $d(c_G,\kappa_j)$ is a sum of $B$ independent Bernoulli variables with mean
$\phi_{Gj}/\pi$, because $c_G$ and $\kappa_j$ are sign sketches of $\bar q_G$ and $\tilde k_j$ under the same
projections.  If $B\phi_{Gj}/\pi\ge T_G+tB$, surviving requires the sum to fall at least $tB$ below its mean,
which Hoeffding's inequality bounds by $e^{-2Bt^2}$.  Counting every other chunk as a survivor and summing
gives the expectation.

\paragraph{Proposition~\ref{prop:anchor}.}
Measure all costs as excess over the baseline $b$.  Split the layers into phases, each ending with an
anchor of the rule, and consider a completed phase whose relayed layers have staleness $1,\dots,m$ and
whose anchor layer is at staleness $m+1$.  The rule pays $\sum_{s\le m}f(s)<a$ for relaying and
$a$ for the anchor, at most $2a$, and it anchored because $\sum_{s\le m+1}f(s)\ge a$.  In the same layers, an
optimal schedule either anchors at least once, paying at least $a$, or relays throughout; in the latter
case its last anchor precedes the phase, so its staleness in each of the $m+1$ layers is at least that of
the rule, and because $f$ is nondecreasing it pays at least $\sum_{s\le m+1}f(s)\ge a$.  Each completed phase
therefore costs the rule at most twice what it costs the optimal schedule, and the final incomplete phase
costs the rule at most $2a$, which gives the bound.  With the forecast $f(s)$ in place of $f(s+1)$, the
rule relays while $E+f(s)<a$, so it may relay one layer at which $E+f(s+1)\ge a$; that layer adds at most
$f(s)+\Delta$ to the phase, which ends with $E<a+\Delta$ before the anchor, so the phase costs at most
$2a+\Delta$, while the optimal schedule still pays at least $a$ in it.  This gives
$(2+\Delta/a)\,\mathrm{OPT}$ plus at most $2a+\Delta\le3a$ for the final phase.

\section{Additional Results}
\label{app:results}

Table~\ref{tab:screening} lists the values behind Figure~\ref{fig:screening}. It shows that convoy screening becomes increasingly effective as the context length grows. From 16K to 128K, the average number of rows per convoy increases from 6.1 to 10.8, while the survivor fraction decreases from 18.5\% to 8.4\%. Consequently, the reduction in sketch comparisons improves from 2.87$\times$ to 5.62$\times$. These results highlight the scalability of convoy screening for long-context attention.

\begin{table}[t]
\centering
\small
\setlength{\tabcolsep}{3pt}
\begin{tabular}{rrrrr}
\toprule
Context & Rows & Survivors & Comparisons & Reduction \\
\midrule
16K & 6.1 & 18.5\% & 34.9\% & 2.87$\times$ \\
32K & 7.4 & 14.2\% & 27.7\% & 3.61$\times$ \\
64K & 9.1 & 10.7\% & 21.8\% & 4.59$\times$ \\
128K & 10.8 & 8.4\% & 17.8\% & 5.62$\times$ \\
\bottomrule
\end{tabular}
\caption{Convoy screening by context length: mean rows per convoy, survivor fraction, sketch
comparisons as a share of per-row screening, and the resulting reduction.}
\label{tab:screening}
\end{table}

\section{Implementation}
\label{app:impl}

\paragraph{Screening.}
Chunk sketches are packed into $B/64$ words and stored once per layer and key--value head.  For a convoy,
the center sketch is computed from the mean of the rows' augmented queries, and one kernel computes the
XOR-popcount distances of all chunks to the center, compares them with the convoy threshold, and compacts
the survivors.  A second kernel, launched over all rows of all convoys, compares each row's sketch with
its prefiltered survivors and writes the admitted challengers, which are scored together with the
deterministic candidates in one batched gather and dot product.

\paragraph{Convoys and anchors.}
Convoys are formed per layer from runs of consecutive query blocks and the query heads of each
key--value group, and their radii are known after the rows' distances to the center are computed.  The
running excess $E_G$ and the last observed excess are two scalars per convoy, carried from layer to layer.

\end{document}

%% file: figures/overview.tex
\definecolor{cNavy}{HTML}{1D3557}
\definecolor{cCoral}{HTML}{E76F51}
\definecolor{cTeal}{HTML}{2A9D8F}
\definecolor{cGray}{HTML}{B0B7C3}
\begin{tikzpicture}[font=\sffamily\small,
  lab/.style={font=\sffamily\scriptsize, text=cNavy},
  ttl/.style={font=\sffamily\bfseries\small, anchor=west}]
\node[ttl] at (-0.3,3.75) {(a) One screen per convoy};
\draw[cNavy!70, ->] (0,1.2) -- (4.8,1.2);
\foreach \d in {0,200,400,600}{\draw[cNavy!70] ({\d/600*4.6},1.2) -- ({\d/600*4.6},1.14); \node[lab, anchor=north] at ({\d/600*4.6},1.15) {\d};}
\node[lab, anchor=north] at (2.4,0.82) {Hamming distance to the convoy's center sketch};
\fill[cTeal!14] (0,1.25) rectangle (3.741,2.9);
\draw[cTeal, dashed, thick] (3.741,1.2) -- (3.741,2.95);
\node[lab, text=cTeal!80!black, anchor=south] at (3.741,2.95) {$\max_i\tau_i+\rho=488$};
\fill[cNavy] (0,1.2) circle (2.2pt);
\node[lab, anchor=south west] at (0.02,1.28) {center};
\fill[cCoral] (0.314,1.62) circle (2pt);
\fill[cCoral] (0.437,1.79) circle (2pt);
\fill[cCoral] (0.253,1.96) circle (2pt);
\fill[cCoral] (0.368,2.13) circle (2pt);
\draw[cCoral, |-|] (0,2.45) -- (0.437,2.45);
\node[lab, text=cCoral, anchor=south west] at (0,2.47) {rows, $\rho=57$};
\draw[cTeal, line width=1.6pt] (2.699,1.22) -- (2.699,1.62);
\draw[cTeal, line width=1.6pt] (2.890,1.22) -- (2.890,1.62);
\draw[cTeal, line width=1.6pt] (3.074,1.22) -- (3.074,1.62);
\draw[cTeal, line width=1.6pt] (3.343,1.22) -- (3.343,1.62);
\draw[cTeal, line width=1.6pt] (3.488,1.22) -- (3.488,1.62);
\draw[cTeal, line width=1.6pt] (3.680,1.22) -- (3.680,1.62);
\draw[cGray, line width=0.9pt] (3.795,1.22) -- (3.795,1.5);
\draw[cGray, line width=0.9pt] (3.818,1.22) -- (3.818,1.5);
\draw[cGray, line width=0.9pt] (3.841,1.22) -- (3.841,1.5);
\draw[cGray, line width=0.9pt] (3.864,1.22) -- (3.864,1.5);
\draw[cGray, line width=0.9pt] (3.887,1.22) -- (3.887,1.5);
\draw[cGray, line width=0.9pt] (3.902,1.22) -- (3.902,1.5);
\draw[cGray, line width=0.9pt] (3.925,1.22) -- (3.925,1.5);
\draw[cGray, line width=0.9pt] (3.948,1.22) -- (3.948,1.5);
\draw[cGray, line width=0.9pt] (3.971,1.22) -- (3.971,1.5);
\draw[cGray, line width=0.9pt] (3.994,1.22) -- (3.994,1.5);
\draw[cGray, line width=0.9pt] (4.017,1.22) -- (4.017,1.5);
\draw[cGray, line width=0.9pt] (4.040,1.22) -- (4.040,1.5);
\draw[cGray, line width=0.9pt] (4.063,1.22) -- (4.063,1.5);
\draw[cGray, line width=0.9pt] (4.079,1.22) -- (4.079,1.5);
\draw[cGray, line width=0.9pt] (4.102,1.22) -- (4.102,1.5);
\draw[cGray, line width=0.9pt] (4.125,1.22) -- (4.125,1.5);
\draw[cGray, line width=0.9pt] (4.148,1.22) -- (4.148,1.5);
\draw[cGray, line width=0.9pt] (4.171,1.22) -- (4.171,1.5);
\draw[cGray, line width=0.9pt] (4.194,1.22) -- (4.194,1.5);
\draw[cGray, line width=0.9pt] (4.217,1.22) -- (4.217,1.5);
\draw[cGray, line width=0.9pt] (4.240,1.22) -- (4.240,1.5);
\draw[cGray, line width=0.9pt] (4.255,1.22) -- (4.255,1.5);
\draw[cGray, line width=0.9pt] (4.278,1.22) -- (4.278,1.5);
\draw[cGray, line width=0.9pt] (4.301,1.22) -- (4.301,1.5);
\draw[cGray, line width=0.9pt] (4.324,1.22) -- (4.324,1.5);
\draw[cGray, line width=0.9pt] (4.347,1.22) -- (4.347,1.5);
\draw[cGray, line width=0.9pt] (4.370,1.22) -- (4.370,1.5);
\draw[cGray, line width=0.9pt] (4.393,1.22) -- (4.393,1.5);
\draw[cGray, line width=0.9pt] (4.416,1.22) -- (4.416,1.5);
\draw[cGray, line width=0.9pt] (4.431,1.22) -- (4.431,1.5);
\draw[cGray, line width=0.9pt] (4.454,1.22) -- (4.454,1.5);
\draw[cGray, line width=0.9pt] (4.477,1.22) -- (4.477,1.5);
\draw[cGray, line width=0.9pt] (4.500,1.22) -- (4.500,1.5);
\draw[cGray, line width=0.9pt] (4.523,1.22) -- (4.523,1.5);
\node[lab, text=cTeal!80!black, anchor=west] at (1.85,1.95) {6 survivors};
\node[lab, text=cGray!60!black, anchor=west] at (3.85,1.95) {34 pruned};
\begin{scope}[xshift=6.0cm]
\node[ttl] at (-0.3,3.75) {(b) Sketch comparisons};
\draw[cNavy!70, ->] (0,0.4) -- (0,3.2);
\draw[cNavy!70] (0,0.4) -- (3.4,0.4);
\fill[cGray] (0.4,0.4) rectangle (1.2,0.4+160*0.0165);
\node[lab, anchor=south] at (0.8,0.4+160*0.0165) {160};
\node[lab, anchor=north, align=center] at (0.8,0.38) {every row\\scans all};
\fill[cNavy!80] (2.0,0.4) rectangle (2.8,0.4+4*0.0165);
\fill[cTeal] (2.0,0.4+4*0.0165) rectangle (2.8,0.4+44*0.0165);
\fill[cCoral] (2.0,0.4+44*0.0165) rectangle (2.8,0.4+68*0.0165);
\node[lab, anchor=south] at (2.4,0.4+68*0.0165) {68};
\node[lab, anchor=north, align=center] at (2.4,0.38) {convoy\\screen};
\node[lab, anchor=west, text=cCoral] at (2.85,1.3) {24 row checks};
\node[lab, anchor=west, text=cTeal!80!black] at (2.85,0.85) {40 chunks};
\node[lab, anchor=west, text=cNavy] at (2.85,0.47) {4 rows};
\end{scope}
\begin{scope}[xshift=11.6cm]
\node[ttl] at (-0.3,3.75) {(c) Anchor when relaying costs as much};
\draw[cNavy!70, ->] (0,0.4) -- (4.5,0.4);
\draw[cNavy!70, ->] (0,0.4) -- (0,3.2);
\foreach \l in {0,6,12,18,24}{\draw[cNavy!70] ({\l*0.18},0.4) -- ({\l*0.18},0.34); \node[lab, anchor=north] at ({\l*0.18},0.35) {\l};}
\node[lab, anchor=north] at (2.2,0.02) {layer};
\node[lab, rotate=90] at (-0.35,1.8) {excess since anchor};
\draw[cCoral, dashed] (0,{0.4+40*0.06}) -- (4.4,{0.4+40*0.06});
\node[lab, text=cCoral, anchor=north east] at (4.4,{0.38+40*0.06}) {anchor cost $A=40$};
\draw[cTeal, line width=1.2pt] plot coordinates {(0.00,0.40) (0.18,0.52) (0.36,0.76) (0.54,1.12) (0.72,1.60) (0.90,2.20) (1.08,0.40) (1.26,0.52) (1.44,0.76) (1.62,1.12) (1.80,1.60) (1.98,2.20) (2.16,0.40) (2.34,0.52) (2.52,0.76) (2.70,1.12) (2.88,1.60) (3.06,2.20) (3.24,0.40) (3.42,0.52) (3.60,0.76) (3.78,1.12) (3.96,1.60) (4.14,2.20)};
\fill[cNavy] (0.00,0.4) circle (2.4pt);
\fill[cNavy] (1.08,0.4) circle (2.4pt);
\fill[cNavy] (2.16,0.4) circle (2.4pt);
\fill[cNavy] (3.24,0.4) circle (2.4pt);
\draw[cGray!70!black, line width=1pt] (0.00,0.18) -- (0.00,0.3);
\draw[cGray!70!black, line width=1pt] (0.72,0.18) -- (0.72,0.3);
\draw[cGray!70!black, line width=1pt] (1.44,0.18) -- (1.44,0.3);
\draw[cGray!70!black, line width=1pt] (2.16,0.18) -- (2.16,0.3);
\draw[cGray!70!black, line width=1pt] (2.88,0.18) -- (2.88,0.3);
\draw[cGray!70!black, line width=1pt] (3.60,0.18) -- (3.60,0.3);
\node[lab, anchor=west] at (0.05,3.42) {break-even: 4 anchors, cost 280};
\node[lab, anchor=west, text=cGray!60!black] at (0.05,3.18) {every 4 layers: 6 anchors, cost 312};
\end{scope}
\end{tikzpicture}